\documentclass[11pt]{article}

\usepackage[preprint]{acl}

\usepackage{times}
\usepackage{latexsym}

\usepackage[T1]{fontenc}

\usepackage[utf8]{inputenc}

\usepackage{microtype}

\usepackage{inconsolata}

\usepackage{graphicx}

\usepackage{amsmath}
\usepackage{amssymb}
\usepackage{multirow}
\usepackage{booktabs}
\usepackage{array}

\title{Past the Plateau: Offline Optimization of Already-Strong Prompts}

\author{Pan Du, Yuyang Liu, Omar Bari \\
  Thomson Reuters Labs \\
  \texttt{\{pan.du, yuyang.liu, omar.bari\}@thomsonreuters.org}}
\begin{document}
\maketitle

\begin{abstract}
A recurring situation in production NLP is a prompt that is already strong, written by domain experts and hardened through search-based optimizers until further manual effort stops paying off. We present an empirical study of \emph{late-stage prompt optimization}, asking whether a lightweight, offline-trained model can extract additional gains from an already-strong prompt cheaply enough to be practical. We study this on two public benchmarks (GSM8K, IFBench), using public data, task-standard metrics, and a specified train/validation/test protocol, and validate it on a proprietary legal citation-verification task derived from a deployed product workflow and an expert-refined prompt, for which we report relative gains only. We find that (i) measurable gains remain past the plateau, including on top of a strong search optimizer it composes with; (ii) the gains come from systematic, bidirectional calibration rather than blunt strictness, and require a learned preference model, since naively sampling and selecting variants does not suffice in the near-ceiling regime; and (iii) how much it helps depends on how much headroom remains, an empirical pattern that can help indicate when to apply it. The method is inexpensive to apply within a task/prompt family: after a one-time offline data-construction and training cost, it produces a candidate static prompt in a single reformulator pass, with no live search loop. This makes it feasible for the late-stage problem rather than cheaper than search at the same task.
\end{abstract}

\section{Introduction}
A recurring situation in production NLP is a prompt that has been heavily engineered, written by domain experts, hardened through search-based optimizers, and refined until further manual effort stops paying off. In these settings the prompt is not weak or underspecified; it is already strong, and the practical question is no longer \emph{how do we find a good prompt} but \emph{can we still extract more from one that is already good, cheaply enough to be worth it?}

This question matters in practice because the cost structure of late-stage improvement is unfavorable. Search- and reflection-based optimizers improve a prompt by repeatedly querying the task executor; pushing an already-strong prompt further means more search, more executor calls, and more wall-clock time for diminishing returns, a cost teams maintaining deployed systems often cannot justify.

We present an empirical study of \emph{late-stage prompt optimization} grounded in public benchmarks and a product-derived proprietary task, characterizing whether and how a lightweight, offline-trained model can improve prompts that are already near the ceiling of existing methods. We study this on two public benchmarks (GSM8K and IFBench) and on a proprietary legal citation-verification task built on data and an expert-refined prompt from a deployed system, which anchors the study in a real product workflow under proprietary disclosure constraints. For the legal task we report relative gains, with absolute numbers reserved for the public benchmarks. The reformulator is a build-time tool, not a serving component: it runs during prompt development to produce a single static prompt that, if adopted, replaces the original after standard prompt-change review.

Our findings are threefold. First, \textbf{gains remain available past the plateau}. A small reformulator improves prompts that experts and strong optimizers such as GEPA had already refined (and it composes with such optimizers rather than competing with them), including in our product-derived legal task. Second, \textbf{the gains come from systematic, bidirectional calibration, not blunt strictness}. The reformulator tightens some judgments and loosens others to match the executor's behavior, and capturing this requires a learned preference model, since naively sampling and selecting variants does not suffice in the near-ceiling regime. Third, \textbf{prompt-quality regime matters}. How much the method helps depends on how much headroom remains, an empirical observation that can help indicate when the technique is worth applying.

\section{Setting}
\paragraph{The practical regime.}
We focus on prompts that are already strong, at or near the point where manual tuning and automatic search have saturated, as is common for mature systems whose prompts encode substantial domain expertise; we use ``plateau'' operationally, not a claim of global optimality. Improving them is hard precisely because they sit near a local optimum: the easy gains are gone, and naive edits typically hurt.

\paragraph{Public benchmarks.}
We use two standard tasks that, usefully, span different amounts of remaining headroom. GSM8K \citep{cobbe2021gsm8k} measures mathematical reasoning by exact-match accuracy on final answers; for capable executors it is near-saturation, leaving little room for further improvement. IFBench \citep{pyatkin2025ifbench} measures fine-grained instruction compliance as the mean constraint-satisfaction rate, and is far from saturated. For both, we start from strong seed prompts (both human-crafted prompts and prompts already optimized by GEPA \citep{agrawal2025gepa}) so that we are genuinely testing late-stage improvement rather than recovery from a weak baseline. All the absolute numbers we report come from these two public benchmarks, using public data and task-standard metrics; our train/validation/test protocol is fully specified (Section~\ref{sec:eval} and Appendix~\ref{app:impl}). The contrast between a near-saturated task (GSM8K) and one with headroom (IFBench) is itself informative about how much late-stage reformulation helps (Section~\ref{sec:results}).

\paragraph{Proprietary legal task.}
We additionally validate on a proprietary legal citation-verification task: given a legal document and its cited authorities, the system classifies whether each citation is accurately characterized. The seed prompt is a production artifact, engineered and iteratively refined by legal-domain practitioners until manual improvement diminished, making it a realistic instance of an already-strong prompt. Because both data and prompt are proprietary, we report only relative gains; see Section~\ref{sec:eval} for the evaluation protocol and Section~\ref{sec:results} for results.

Because the task is class-imbalanced and legally sensitive, we also examined class-wise behavior internally, with particular attention to false-PASS shifts. These diagnostics are not released, as they expose proprietary label distributions and thresholds.

\paragraph{Scope.}
This is an offline improvement \emph{study} of a build-time prompt-development tool, not a report of a deployed reformulator. We use data and prompts originating from a deployed product workflow to ask whether late-stage reformulation helps and why. The reformulator itself is not intended to run in production; the production-facing artifact would be a static prompt that replaces the seed only after ordinary prompt-change review. The resulting insights, about the size and source of late-stage gains, the cost trade-offs, and the conditions under which the technique helps, are intended to be useful to practitioners facing the same plateau in their own systems.

\section{Method}
\emph{Why preference learning?} LLM behavior is sensitive to prompt wording \citep{sclar2024quantifying}, so for a given executor some variant of a strong prompt elicits better-calibrated decisions. A reformulator trained on which variants score higher learns this alignment directly, consistent with our best-of-$K$ result (Section~\ref{sec:results}).

We study a lightweight reformulator: a small sequence-to-sequence model that maps a strong input prompt to a candidate improved variant in a single forward pass, aiming to improve an already-strong prompt without modifying the executor, without test-time search, and at a cost a team can absorb.

\paragraph{Setup.}
Given an input prompt $p$ and a frozen task executor $M$, the executor produces outputs $M(p \oplus x)$ on task inputs $x$. We learn a reformulator $\pi_\theta(\hat{p}\mid p)$ that produces a refined prompt $\hat{p}$ maximizing task performance under $M$:
\begin{equation}
  \begin{split}
    &\max_{\theta}\;\mathbb{E}_{\hat{p}\sim\pi_\theta(\cdot\mid p)}\big[R(\hat{p})\big],\\
    &R(\hat{p})=\mathbb{E}_{x\sim T}\big[\mathrm{Score}(M(\hat{p}\oplus x))\big].
  \end{split}
\end{equation}
The executor is never modified and is treated as a black box, so the approach is compatible with proprietary or API-only executors; improvement comes entirely from adapting the prompt, not the model.

Rather than running a fresh search every time, we pay the evaluation cost once, offline, to build training data; thereafter producing a candidate improved prompt is a single reformulator forward pass with no further optimization-specific executor calls. We report concrete costs in Section~\ref{sec:results}. The method composes with search-based optimizers rather than replacing them, addressing the harder late-stage problem where search plateaus. The reformulator is trained per task and prompt family (extending it across tasks is future work, Section~\ref{sec:limitations}).

\paragraph{Offline preference learning.}
The reformulator is trained on preferences derived from task execution, collected fully offline and decoupled from training. For each input prompt we sample $K$ candidate variants, execute each on task inputs with the frozen executor, and score them with a task-specific metric; higher- and lower-scoring variants form preference pairs $(\hat{p}^+,\hat{p}^-)$. Offline collection is a deliberate choice: running reformulator, executor, and evaluator together online is memory-intensive, whereas offline collection is parallelizable and lets us filter pairs before training. To obtain sufficient signal from a single strong prompt, we randomly partition the task data into $M$ subgroups and evaluate variants per subgroup, yielding up to $MK$ variant--reward pairs without human annotation.

\paragraph{Training.}
We train with Direct Preference Optimization (DPO) \citep{rafailov2024dpo}, which avoids a separate reward model and accommodates the reformulator and executor being different base models, since the preference signal comes entirely from executor behavior. We add a light token-level likelihood (NLL) term on the higher-scoring variant to keep reformulations linguistically faithful to the original intent (important when reformulator and executor differ in style), giving the objective
\begin{equation}
\mathcal{L} = \mathcal{L}_{\mathrm{DPO}} + \alpha\,\mathcal{L}_{\mathrm{NLL}},
\end{equation}
and we filter preference pairs whose score gap is below a margin $\epsilon$ to reduce noise. The reformulator is the only trainable component; the executor stays frozen throughout.

\section{Evaluation Methodology}
\label{sec:eval}
We describe the two evaluation protocols separately: the public-benchmark protocol (public data, fully specified) and the legal-task protocol (procedure specified, data proprietary).

\paragraph{Public benchmarks.}
On GSM8K we use exact-match accuracy on final answers. On IFBench we measure instruction compliance as the fraction of satisfied constraints per example, counting a constraint satisfied if any normalized output variant (e.g., trimmed lines, removed markdown) meets it. Scores are averaged over the test set. For our reformulator we also average over four independent samples; the baselines (Base, MIPROv2, GEPA) each output a single prompt, evaluated once. We evaluate two strong-seed conditions (human-crafted prompts and GEPA-optimized prompts) and compare against the original prompt and two representative optimizers, MIPROv2 \citep{opsahlong2024mipro} and GEPA \citep{agrawal2025gepa}. For the public benchmarks we report point performance and rely on effect sizes, which are large and consistent across executors; we reserve formal significance testing for the legal task (below), where the small test set makes it most necessary.

\paragraph{Proprietary legal task.}
For the legal task we follow the same logic but report results so as to respect proprietary constraints. The task is a binary PASS/FAIL classification of whether each cited authority is accurately characterized; a third category of non-applicable items is excluded from scoring. Ground truth is produced by subject-matter experts annotating sample-by-sample, with a train/dev/test split. The labels are class-imbalanced in favor of PASS; we therefore down-sample the majority PASS class and train on a balanced subset of the down-sampled data, and we evaluate with \textbf{macro-F1 over the PASS/FAIL classes}, which weights the minority FAIL class equally rather than letting majority accuracy dominate. We characterize the data qualitatively (binary, expert-labeled, PASS-majority) and withhold exact counts and the class ratio, which are proprietary (see ``Reporting under proprietary constraints'' below). Given the small held-out test set, we assess significance with a paired approximate-randomization test over test examples (10{,}000 iterations): for each example we randomly exchange the seed and reformulated predictions, recompute the macro-F1 difference, and compare the observed improvement against the resulting null distribution. The reported prompt is selected on the dev set and evaluated on the test set, which is used for neither training nor selection (Appendix~\ref{app:protocol}).

\paragraph{Reporting under proprietary constraints.}
For the legal task we report only \emph{relative} changes in macro-F1 and withhold absolute performance, dataset size, label distribution, and prompt text, as these derive from a proprietary system. The public benchmarks therefore serve as the reproducible backbone, with the legal task as a product-derived validation point; the procedure is specified so it can be replicated in other proprietary settings even though the data cannot.

\paragraph{Automated vs.\ human evaluation.}
Public-benchmark scoring is automated against gold answers; the legal task rests on expert human labels, since correctness there is a matter of legal judgment.

\section{Results and Deployment Insights}
\label{sec:results}
This section reports the gains, their cost, and when the method is worth applying.

\subsection{Gains past the plateau}
\paragraph{Strong human-crafted prompts.}
Starting from strong human-written prompts, the reformulator improves performance on both benchmarks (Table~\ref{tab:human}). On IFBench, which has real headroom, gains are substantial: instruction compliance rises $28.91 \rightarrow 38.09$ (Qwen3-4B) and $33.87 \rightarrow 40.13$ (Ministral-3-14B). On near-saturated GSM8K, gains are present but smaller (e.g., $84.8 \rightarrow 90.3$, Qwen3-4B).

\begin{table}[t]
\centering
\small
\begin{tabular}{llcc}
\toprule
Executor & Optimizer & GSM8K & IFBench \\
\midrule
\multirow{4}{*}{Qwen3-4B}
 & Base    & 84.8  & 28.91 \\
 & MIPROv2 & 90.1  & 31.97 \\
 & GEPA    & 91.6  & 31.29 \\
 & Ours    & 90.3  & \textbf{38.09} \\
\midrule
\multirow{4}{*}{Ministral-3-14B}
 & Base    & 83.09 & 33.87 \\
 & MIPROv2 & 76.27 & 35.54 \\
 & GEPA    & 88.93 & 37.76 \\
 & Ours    & \textbf{93.18} & \textbf{40.13} \\
\bottomrule
\end{tabular}
\caption{Reformulating strong human-crafted prompts. Best result per column in bold. For Ours, scores average four independent reformulator samples; baselines use a single prompt.}
\label{tab:human}
\end{table}

\paragraph{Already-optimized prompts.}
The more demanding test is whether reformulation adds anything \emph{on top of} a strong search-based optimizer. Applying it to GEPA-optimized prompts yields further gains (Table~\ref{tab:gepa}). On IFBench, scores rise $31.6 \rightarrow 40.3$ (Qwen3-4B) and $40.8 \rightarrow 44.4$ (Ministral-3-14B), showing the method captures signal that iterative search did not fully exploit. On near-saturated GSM8K the additional gain is small (e.g., $86.59 \rightarrow 87.26$, Ministral-3-14B), consistent with little headroom remaining. Reformulation is thus complementary to existing optimization, composing with it rather than replacing it. As a representative check on public data, the GEPA+Ours improvement on IFBench/Ministral-3-14B is statistically significant under the same paired approximate-randomization test used for the legal task (two-sided $p=0.044$). Given the cost of recovering per-example outputs for all configurations, we report effect sizes for the remaining settings.

\begin{table}[t]
\centering
\small
\begin{tabular}{llcc}
\toprule
Executor & Setting & GSM8K & IFBench \\
\midrule
\multirow{2}{*}{Qwen3-4B}
 & GEPA        & 87.02 & 31.6 \\
 & GEPA+Ours   & 88.04 & \textbf{40.3} \\
\midrule
\multirow{2}{*}{Ministral-3-14B}
 & GEPA        & 86.59 & 40.8 \\
 & GEPA+Ours   & 87.26 & \textbf{44.4} \\
\bottomrule
\end{tabular}
\caption{Reformulating GEPA-optimized prompts on top of a strong search optimizer. Best result per column in bold. For GEPA+Ours, scores average four independent reformulator samples; baselines use a single prompt.}
\label{tab:gepa}
\end{table}

\paragraph{Proprietary legal task.}
On the proprietary legal citation-verification task, reformulating the expert-refined production seed yields a statistically significant relative improvement in macro-F1 (paired approximate-randomization test over test examples, one-sided $p=0.014$, two-sided $p=0.032$). We report this gain as relative-only per our proprietary-data policy (Section~\ref{sec:eval}). Internal class-wise diagnostics showed positive relative F1 movement for both PASS and FAIL, with a smaller gain on the minority FAIL class; these diagnostics were used to interpret the result as an offline improvement signal rather than a production-approval criterion. The seed here is not a synthetic baseline but a prompt that domain practitioners had already refined to the point of diminishing manual returns; measurable headroom nonetheless remained, and the method captured part of it.

\subsection{Practicality and the role of the learned model}
The method targets a harder problem than search optimizers face: improving prompts already at the point of diminishing returns. As Table~\ref{tab:gepa} shows, it composes with GEPA rather than competing, picking up gains past where search plateaus. Cost here is a question of feasibility, not competitive advantage.

\paragraph{The method is inexpensive in absolute terms.}
Building the reformulator is a one-time offline cost within a task/prompt family. For the legal task, preference-data generation required $27 \times 10 \times 25 = 6{,}750$ executor calls (27 data subgroups, 10 candidate variants, 25 problems each), consuming ${\approx}101$M input and ${\approx}10$M output tokens at an estimated ${\approx}\$453$. For IFBench, data generation took ${\approx}1.5$h on four A10G GPUs and training ${\approx}20$min on a single GPU. After training, producing a candidate improved prompt is a single reformulator forward pass with no additional optimization-specific executor calls, and the reformulated prompt was slightly shorter than the seed ($4{,}176 \rightarrow 4{,}071$ tokens), so it did not increase input-token cost (Appendix~\ref{app:reporting}). The optimization cost is thus paid offline, and applying the resulting prompt adds no live search, executor loop, or additional served model. The remaining serving checks are those of a standard prompt swap---input length, output length, latency, parse stability, and regression behavior---rather than the scalability of a new online component (Section~\ref{sec:limitations}).

\paragraph{Deployment-readiness interpretation.}
The legal result is evidence of offline improvement, not live deployment impact. Because what would deploy is a static prompt replacing the seed, production use requires validating that prompt change (regression evaluation, class-wise false-PASS/FAIL monitoring, expert review of changed decisions), not instrumenting a new model service (Section~\ref{sec:limitations}).

\paragraph{Why a learned model, rather than just sampling and selecting?}
A natural question is whether a learned reformulator is needed at all, or whether one could simply sample $K$ variants of the seed and keep the best (best-of-$K$). In the late-stage regime it does not suffice. On IFBench with $K{=}20$, selecting the best variant over $N{=}300$ validation items scored $0.3980$, \emph{below} the seed prompt ($0.4082$), and the locally selected winner scored only $0.3537$ on the test set. Because strong-seed variants cluster tightly, selection signal-to-noise is low: best-of-$K$ picks a lucky candidate that does not generalize. The learned model instead captures generalizable preferences, the bidirectional calibration of Section~\ref{sec:calibration} that a single variant cannot. In the near-ceiling regime, selection does not solve the problem; learning the preference structure does.

\subsection{When it helps: the headroom regime}
A consistent pattern is that \emph{how much} the method helps depends on \emph{how much headroom remains}, visible directly in the public benchmarks: near-saturated GSM8K yields small late-stage gains, while IFBench, far from saturation, yields large ones under the identical method. The legal task sits in between, with meaningful but bounded gains over an already-strong production prompt.

As an empirical heuristic, this suggests late-stage reformulation is most worth applying when the executor is not already at ceiling. Where a prompt is already near-saturated (as GSM8K is for capable executors), the method does little. More tentatively, our observations suggest that seed quality may affect optimization dynamics: already-strong seeds tend to yield smaller, more stable gains, while weaker seeds may leave larger but noisier opportunities. We treat this as an emerging characterization rather than a controlled finding.

\subsection{What changes: calibration, not added strictness}
\label{sec:calibration}
We analyzed what the reformulator changes by tracing prompt edits to output changes and reviewing the attributions with subject-matter experts on the legal task. The recurring pattern is \textbf{calibration rather than added strictness}: the reformulator does not uniformly make the prompt more demanding but tightens some judgments and loosens others to match the task. The analysis is illustrative rather than exhaustive (a fuller categorization is future work). The resulting edits are inspectable and, in our review, intelligible to domain experts.

The gains appear to come from this domain-specific calibration rather than from mechanical scaffolding (formatting, verbose step-by-step guidelines). This is relevant given the trajectory of executor capability: as instruction-following improves, mechanical scaffolding is increasingly absorbed by the model, while domain-specific calibration is plausibly more durable. We frame this as a hypothesis consistent with our analysis, not a controlled finding (Section~\ref{sec:limitations}).

Concretely, on the legal task a structured review of representative cases shows the calibration is \emph{bidirectional}. In some cases the reformulated prompt becomes \emph{stricter}, e.g., catching a meaning inversion or flagging an unsupported date that the seed prompt passed; in others it becomes \emph{more lenient}, e.g., recognizing equivalent phrasings or generalizing an evidentiary standard the seed prompt applied too narrowly. This two-directional pattern, rather than uniform tightening or loosening, is what we mean by executor-aligned calibration: the reformulator adjusts the prompt toward the task's decision boundary in both directions, which a single scalar reward does not capture.

\subsection{Generalization across tasks and executors}
Although our product-derived evidence is from one domain, the public-benchmark results span two tasks and two executor families (Qwen3-4B and Ministral-3-14B), including heterogeneous settings where the reformulator and executor are different base models. The method improves prompts across these settings, suggesting it is not specific to one task or model family.

\section{Related Work}
\label{sec:relatedwork}
Automatic prompt optimization has been studied through search, rewriting, and feedback-driven iteration. Methods such as APE \citep{zhou2023ape}, ProTeGi \citep{pryzant2023protegi}, and RLPrompt \citep{deng2022rlprompt} refine prompts via sampling, critique, or reinforcement learning, while MIPROv2 \citep{opsahlong2024mipro} and GEPA \citep{agrawal2025gepa} use Bayesian or evolutionary search with execution feedback. These methods perform per-use search at optimization time. Our study instead examines a reformulator that moves the cost to training time and produces a candidate improved prompt in a single reformulator inference step, which is what makes it inexpensive to apply. A related line learns prompt optimizers from preference or synthetic feedback (e.g., SIPDO \citep{yu2026sipdo}), typically via iterative or closed-loop optimization; we operate fully offline and black-box. A closely related approach, BPO \citep{cheng2024bpo}, learns a prompt rewriter by supervised fine-tuning (SFT) on (original, improved) pairs. This is algorithmically equivalent to the SFT-on-chosen-variants condition that our $\beta{=}0$ ablation isolates (Appendix~\ref{app:ablation}). The training data is identical, and the only difference is whether a contrastive preference signal is used. Removing the contrastive signal degrades performance substantially in the late-stage regime ($0.3486$ vs.\ $0.4030$ on IFBench), indicating that directional SFT is insufficient when candidate prompts share intent and differ only in fine-grained surface form. BPO additionally relies on LLM-judged preferences rather than task metrics; in our legal setting, prompts preferred by LLM or human judges did not always score higher on the task.

A separate line uses reinforcement learning to optimize prompts, including PRewrite \citep{kong2024prewrite} and policy-gradient methods such as GRPO. We position against these conceptually rather than empirically. Online RL requires rollouts that hold the policy and executor in memory simultaneously (we hit out-of-memory at the rollout step on $4{\times}$A10G GPUs) or, for API-served executors, thousands of rollout calls per update at prohibitive cost, counter to the offline, low-cost regime this work targets. The coarse binary rewards typical of these methods are also poorly suited to near-ceiling tasks. Offline preference learning decouples executor inference from training, making our setting tractable.

Other approaches use gradient-based learning, including discrete relaxation \citep{wen2023hardprompts} and soft-prompt tuning \citep{lester2021power,li2021prefix}, which require white-box access, and instruction tuning / RLHF \citep{wei2022finetuned,ouyang2022instruct}, which update model parameters. In contrast, our setting keeps the executor frozen and operates in natural-language space, making it applicable to proprietary, API-only deployments. Relative to these, we contribute an empirical characterization of late-stage prompt improvement: when it helps as a function of remaining headroom, evidence that its gains come from calibration rather than added strictness, and that it composes with existing optimizers, validated on public benchmarks and a proprietary product-derived task under disclosure constraints.

\section{Conclusion}
We studied whether a lightweight, offline-trained reformulator can extract further gains from already-strong prompts. Across two public benchmarks and a proprietary legal task, measurable gains remain past the plateau, including on top of a strong search optimizer, and they come from calibration rather than added strictness. The gains depend on remaining headroom, an empirical pattern that can help indicate when the technique is worth applying, and they require a learned preference model rather than cheap selection. These findings, with the evaluation methodology for proprietary settings, are intended to help practitioners facing the same plateau.

\section{Limitations}
\label{sec:limitations}
\paragraph{Single proprietary product domain.}
Our product-derived evidence comes from one proprietary legal task. While the public benchmarks span two tasks and two executor families, we cannot claim the magnitude of gains observed in this proprietary setting generalizes across domains; the legal result should be read as one grounded data point, not a guarantee.

\paragraph{An improvement study, not a deployed method.}
We use data and an expert-refined prompt drawn from a deployed system, but the reformulator itself is not running in production. Our claims concern offline improvement and analysis; we do not report production deployment, online metrics, live user impact, human-review throughput, escalation rates, or A/B-test results. Consequently, the legal-task result should be read as evidence that late-stage reformulation can improve a production-derived prompt offline, not as evidence that the reformulated prompt is ready for live deployment.

\paragraph{Proprietary constraints limit external verification.}
For the legal task we report relative gains only and withhold absolute scores, dataset size, label distribution, and prompt text. This is a deliberate confidentiality choice, but it means the legal results cannot be independently reproduced; we rely on the public benchmarks, whose data and metrics are public, for reproducible evaluation.

\paragraph{Exploratory analyses.}
The calibration analysis (Section~\ref{sec:calibration}) is structured but illustrative, reviewed with experts on a limited set of cases rather than exhaustively categorized. The regime/headroom characterization is an emerging observation from our data, not a controlled study. Both should be read as hypotheses motivating further work.

\paragraph{Task- and prompt-family-specific scope.}
The reformulator is trained per task/prompt family, and the amortization benefit applies only within that scope. For organizations maintaining many unrelated prompts, the offline data-generation and training cost may need to be paid repeatedly, so the method is most attractive when several prompts share a task family or when the target prompt is sufficiently important to justify a dedicated optimization pass. A multi-task reformulator that generalizes across tasks, and iterative multi-round preference learning, are natural next steps. The method also currently addresses instruction reformulation only, not example selection, tool-calling policies, retrieval configuration, or post-processing logic.

\paragraph{Executor capability trends.}
As executors become more robust to prompt phrasing, the value of generic late-stage reformulation may decrease, since some categories of prompt improvement (formatting, mechanical step-by-step guidelines) are already increasingly absorbed by stronger instruction-following. Our analysis suggests the gains we observe come more from domain-specific calibration, which we expect to be more durable, but we have not isolated this effect in a controlled comparison, and the long-run necessity of the technique remains an open question.

\paragraph{Evaluation split and context overlap.}
The legal train/dev/test partition is a fixed-seed split at the level of citation-verification instances. The task is retrieval-grounded: each instance is evaluated against supporting documents surfaced by relevance search over a shared corpus, so instances in different splits may draw on overlapping source documents. This overlap is intrinsic to the task rather than an artifact of the split; a clean document-level partition is not well defined here, since each instance cites multiple documents and documents recur across instances by construction. We note, however, that the reformulator never observes documents directly (it is trained only on prompt-variant preferences; see the governance statement), so this overlap pertains mainly to the executor's scoring environment rather than to information the reformulator ingests directly; and because the seed and reformulated prompts are scored on a common test set, it affects both arms equally. The public-benchmark results, which do not have this retrieval-overlap structure, provide corroborating evidence under a fully specified public evaluation protocol. A fuller treatment of corpus overlap in retrieval-grounded evaluation is left to future work.

\paragraph{Empirical comparison to RL-based methods.}
We compare against search-based optimizers (MIPROv2, GEPA) and, via ablation, against SFT-style rewriting (BPO-equivalent), but we do not provide head-to-head empirical comparisons against online RL methods such as PRewrite or GRPO. As discussed in Section~\ref{sec:relatedwork}, these are impractical in our offline, resource-constrained setting (rollout memory, API cost) and structurally mismatched to the near-ceiling regime; a controlled empirical comparison under settings where they are feasible remains future work.

\paragraph{What deploys is a prompt, not a model.}
The reformulator is a build-time tool: it is run once to produce an optimized prompt, which then replaces the seed prompt in the existing system. What deploys is a static prompt occupying the same slot as the seed, not a model serving live traffic, so the reformulator introduces no new serving path, latency, or throughput considerations. The relevant deployment question is the validation any prompt change requires in a high-stakes workflow, namely regression testing and expert review of the new prompt, which we did not perform and which would precede production use. A prompt swap can still affect input and output token counts, which should be checked for the specific prompt.

\section*{Data Governance and Ethics}

\paragraph{Data flow.}
For the legal task, candidate prompt variants are generated from the expert-refined seed prompt. Each variant is then executed by the frozen task executor over proprietary task instances to obtain a task score. These scores define scalar preferences between prompt variants. The reformulator is trained on the resulting prompt-variant preferences; it does not directly ingest legal documents, cited authorities, annotations, or case text.

\paragraph{Protected assets and access controls.}
The protected assets are the proprietary legal documents, citation-verification instances, expert annotations, seed prompt, generated prompt variants, preference data, and trained reformulator checkpoints. The task executor was accessed through a commercial LLM API under a zero-data-retention agreement, under which the provider does not retain submitted data or use it for training. We release no proprietary data, prompts, expert annotations, generated variants, preference pairs, or trained checkpoints, and we report only relative performance changes for the legal task.

\paragraph{Residual privacy risks.}
Although the reformulator does not directly observe legal documents, this does not eliminate all privacy risk. Document content influences the scalar task scores that rank candidate variants, and those preferences may encode aggregate information about the proprietary data distribution, annotation policy, or recurring failure modes. In addition, case-specific content could in principle enter generated prompts through the variant-generation process if such content were present in the seed prompt or otherwise surfaced during prompt editing. We therefore distinguish direct document memorization, which is structurally limited by excluding document text from reformulator inputs, from indirect leakage through prompt variants, preference labels, or the final reformulated prompt, which we do not rule out formally.

\paragraph{Leakage checks and limitations.}
We ran a leakage audit over all legal-task prompt artifacts considered in this study, including reformulator-generated variants, final reformulated prompts, and GEPA-generated prompt artifacts. The audit checked verbatim $n$-gram overlap (8 to 20 consecutive tokens) and regex patterns for legal identifiers (citations, docket numbers, case names, and internal IDs) against the legal task corpus and the task instances used to derive the preference scores. Matches already present in the seed prompt were excluded so the audit measured newly introduced content. The reformulator outputs showed no novel verbatim overlap and no legal-identifier hits at any threshold. By contrast, the audit found limited novel verbatim overlap in GEPA-generated prompts, confined to a single source document; no legal identifiers were detected in those prompts. In this legal-task run, the finding motivates treating search-generated prompt artifacts, not only training data and final prompts, as protected assets. Consistent with the reformulator's restricted data flow, we did not detect such leakage in reformulator outputs. The audit covers verbatim and identifier-level overlap; it does not address paraphrased or semantic leakage, which we do not rule out formally. We make no de-identification claim regarding the underlying legal data.

\appendix

\section{Ablation Study}
\label{app:ablation}
All ablations use Qwen3-4B as the executor and a human-crafted prompt as initialization, evaluated on IFBench (chosen for its higher reward variance, which yields more informative preference signal). Table~\ref{tab:ablation} reports the four design axes.

\begin{table}[h]
\centering
\small
\begin{tabular}{llc}
\toprule
Axis & Setting & IFBench \\
\midrule
\multirow{3}{*}{Training obj.\ ($\alpha$)}
 & $\alpha{=}0.0$ (DPO only)        & 0.3827 \\
 & $\alpha{=}0.1$ (DPO + light NLL) & \textbf{0.4030} \\
 & $\alpha{=}1.0$ (DPO + heavy NLL) & 0.3668 \\
\midrule
\multirow{4}{*}{DPO penalty ($\beta$)}
 & $\beta{=}0.0$ (no DPO / SFT)     & 0.3486 \\
 & $\beta{=}0.1$ (weak reg.)        & 0.3627 \\
 & $\beta{=}0.2$ (balanced)         & \textbf{0.4030} \\
 & $\beta{=}0.5$ (strong reg.)      & 0.3628 \\
\midrule
\multirow{3}{*}{Margin ($\epsilon$)}
 & $\epsilon{=}0.5$ (low)           & 0.3577 \\
 & $\epsilon{=}1.0$ (balanced)      & \textbf{0.4030} \\
 & $\epsilon{=}2.0$ (high)          & 0.3855 \\
\midrule
\multirow{3}{*}{Pairing}
 & w/o anchor                       & 0.3895 \\
 & w/ anchor                        & \textbf{0.4030} \\
 & flip pairs                       & 0.3900 \\
\bottomrule
\end{tabular}
\caption{Ablations on IFBench (Qwen3-4B, human seed). Preference learning ($\beta{>}0$) is essential; a light NLL term ($\alpha{=}0.1$) helps; a moderate margin ($\epsilon{=}1.0$) and anchoring the original prompt perform best.}
\label{tab:ablation}
\end{table}

The $\beta{=}0$ row removes the contrastive DPO signal, reducing the objective to SFT on the chosen variants; the $5.4$pp gap to full DPO ($0.3486 \rightarrow 0.4030$) isolates the contribution of contrastive preference learning and serves as our comparison point against BPO-style supervised rewriting (Section~\ref{sec:relatedwork}). Flipping preference pairs (treating the original prompt as preferred) degrades performance, confirming that the reformulator must be trained to improve upon, not preserve, the input.

\section{Implementation Details}
\label{app:impl}
The reformulator is initialized from Qwen3-4B and fine-tuned with LoRA (rank $r{=}64$, $\alpha_{\text{LoRA}}{=}128$, dropout $0.1$) on all attention and feed-forward projections, using the TRL DPO trainer. Training uses batch size $48$, learning rate $2{\times}10^{-6}$, BF16, with DPO $\beta{=}0.2$ and NLL weight $\alpha{=}0.1$. Preference data is generated with Qwen3-4B at sampling temperature $\tau{=}1.2$ for diversity; pairs with reward gap below $\epsilon$ are filtered, and log-probabilities are length-normalized to avoid length bias. Data generation for IFBench takes ${\approx}1.5$h on $4{\times}$A10G (24GB) GPUs; reformulator training takes ${\approx}20$min on one GPU.

\begin{table*}[t]
\centering
\small
\setlength{\tabcolsep}{5pt}
\begin{tabular}{@{}llccccccc@{}}
\toprule
\multirow{2}{*}{Benchmark} & \multirow{2}{*}{Executor} & \multirow{2}{*}{Seed prompt}
  & \multicolumn{5}{c}{Problems}
  & \multirow{2}{*}{DPO Pairs} \\
\cmidrule(lr){4-8}
 & & & Source & Used & Train & Val & Test & \\
\midrule
\multirow{4}{*}{GSM8K}
  & \multirow{2}{*}{Qwen3-4B}       & Human & \multirow{4}{*}{7{,}473} & \multirow{4}{*}{7{,}473} & \multirow{4}{*}{7{,}233} & \multirow{4}{*}{240} & \multirow{4}{*}{1{,}319} & 185 \\
  &                              & GEPA  &  &  &  &  &  & 201 \\
  & \multirow{2}{*}{Ministral-3-14B} & Human &  &  &  &  &  & 746 \\
  &                              & GEPA  &  &  &  &  &  & 872 \\
\midrule
\multirow{4}{*}{IFBench}
  & \multirow{2}{*}{Qwen3-4B}       & Human & \multirow{4}{*}{14{,}971} & \multirow{4}{*}{4{,}512} & \multirow{4}{*}{4{,}212} & \multirow{4}{*}{300} & \multirow{4}{*}{294} & 473 \\
  &                              & GEPA  &  &  &  &  &  & 540 \\
  & \multirow{2}{*}{Ministral-3-14B} & Human &  &  &  &  &  & 644 \\
  &                              & GEPA  &  &  &  &  &  & 608 \\
\bottomrule
\end{tabular}
\caption{Dataset statistics and number of preference pairs used for DPO training, for the public benchmarks (legal-task counts are withheld; see Section~\ref{sec:eval}). \emph{Source} is the full public training split and \emph{Used} the subset processed during offline data collection; \emph{Val} is split from \emph{Used} for prompt selection, with \emph{Train} the remainder ($\text{Train}=\text{Used}-\text{Val}$). \emph{Test} is the separate held-out public test set.}
\label{tab:dataset_stats}
\end{table*}

\section{Reporting and Operational Accounting}
\label{app:reporting}
\begin{table}[t]
\centering
\small
\begin{tabular}{lc}
\toprule
Diagnostic & Reporting status \\
\midrule
Relative macro-F1 change & Reported \\
Approximate-randomization test & $p=0.014$ (1-sided) \\
 & $p=0.032$ (2-sided) \\
Absolute macro-F1 & Withheld \\
Dataset size & Withheld \\
Class distribution & Withheld \\
PASS/FAIL confusion matrix & Withheld \\
False-PASS change & Internally reviewed \\
False-FAIL change & Internally reviewed \\
SME review of representative flips & Performed qualitatively \\
\bottomrule
\end{tabular}
\caption{Reporting and review status for the proprietary legal task. Confidentiality constraints prevent release of absolute scores, dataset size, label distribution, and confusion matrices; we therefore interpret the legal result as offline validation rather than live deployment evidence.}
\label{tab:legal-reporting}
\end{table}

\begin{table}[t]
\centering
\small
\begin{tabular}{p{0.58\linewidth}r}
\toprule
Quantity & Legal task \\
\midrule
Executor calls for preference data & $6{,}750$ \\
Input tokens for preference data & ${\approx}101$M \\
Output tokens for preference data & ${\approx}10$M \\
Estimated executor cost & ${\approx}\$453$ \\
Reformulator training time & ${\approx}20$ min \\
Reformulator training hardware & 1 GPU \\
Seed prompt length & $4{,}176$ tokens \\
Reformulated prompt length & $4{,}071$ tokens \\
Additional served executor calls vs.\ seed & 0 \\
\bottomrule
\end{tabular}
\caption{Operational accounting for the proprietary legal task. The optimization cost is paid offline; applying the reformulated prompt does not add a live search loop, additional served executor calls, or a new served model relative to the seed prompt. We measured prompt input length; output-token, latency, and parse-stability effects remain prompt-swap checks for production review.}
\label{tab:ops-cost}
\end{table}

\section{Leakage Audit Details}
\label{app:leakage}

\begin{table}[t]
\centering
\small
\setlength{\tabcolsep}{4pt}
\begin{tabular}{@{}lccp{0.30\linewidth}@{}}
\toprule
Artifact group & \shortstack{Novel\\overlap} & \shortstack{Ident.\\hits} & Notes \\
\midrule
Reformulator-generated variants & 0 & 0 & No detected novel verbatim or identifier leakage \\
Final reformulated prompt & 0 & 0 & No detected novel case-specific content \\
GEPA-generated prompts & $>0$ & 0 & Confined to two GEPA prompts and one source document \\
\bottomrule
\end{tabular}
\caption{Leakage-audit summary for legal-task prompt artifacts. Novel overlap excludes text already present in the seed prompt. Identifier hits include legal citations, case names, docket-number-like strings, and internal identifiers. The audit covers verbatim and identifier-level overlap, not paraphrased or semantic leakage.}
\label{tab:leakage-audit}
\end{table}

\section{Evaluation Protocol Details}
\label{app:protocol}
On the public benchmarks, scores are averaged over the test set. For our reformulator, we additionally average over four independent reformulator samples; the baselines use their single final prompt. On the legal task, ground-truth PASS/FAIL labels are produced by subject-matter experts annotating sample-by-sample under a train/dev/test split; PASS is down-sampled in training to mitigate class imbalance, and we report macro-F1 over the PASS/FAIL classes (excluding non-applicable items). Significance is assessed by a paired approximate-randomization test over test examples (10{,}000 iterations, one-sided), comparing the reformulated prompt against the seed (one-sided $p=0.014$, two-sided $p=0.032$); we adopt this test rather than a bootstrap because the held-out test set is small. When a single deployable prompt is required, as for the legal task, we select the best reformulated variant on the held-out dev set and evaluate it once on the test set, which is used for neither training nor selection; the significance above is computed on that clean test set. When reporting aggregate performance, as on the public benchmarks, we instead average over reformulated variants rather than selecting one. Per proprietary-data policy, only relative changes are reported for the legal task.

\clearpage
\bibliography{custom}

\end{document}